\documentclass[11pt,twocolumn]{article}
\usepackage[a4paper,margin=25mm]{geometry}
\usepackage[T1]{fontenc}
\usepackage{lmodern}
\usepackage{amsmath,amssymb}
\usepackage{graphicx}
\usepackage{booktabs}
\usepackage{xcolor}
\usepackage[numbers,sort&compress]{natbib}
\usepackage[colorlinks=true,citecolor=blue,linkcolor=black,urlcolor=black]{hyperref}

\newcommand{\crisp}{CRISP}
\newcommand{\softcrisp}{SoftCRISP}

\title{CRISP: Cluster-and-Refine Superpixels with a Differentiable Counterpart}
\author{Teppei Suzuki\\SB Intuitions}
\date{}

\begin{document}
\maketitle

\begin{abstract}
Superpixels are used as image units, for example as tokens of vision transformers.
This calls for methods that scale to large images and run on GPUs, both with and without gradients.
We present CRISP, a superpixel algorithm that clusters a block-averaged image with SLIC and then refines the segment boundaries from coarse to full resolution while keeping every segment connected.
On BSDS500, NYUV2, SBD, and SUNRGBD, CRISP is comparable to or better than ETPS in boundary recall and undersegmentation error and runs 12--39$\times$ faster on a single CPU thread.
It processes a 256-megapixel image at 43\,MP/s on one thread, and a CUDA implementation reaches up to 374\,MP/s on a Tesla T4.
We also present SoftCRISP, a differentiable version with fused CUDA kernels.
SoftCRISP has a lower undersegmentation error than DiffSLIC on all four datasets, and is 2.7--6.1$\times$ faster than an accelerated DiffSLIC on a Tesla T4 while using less memory.
Code: \url{https://github.com/perrying/CRISP}.
\end{abstract}

\section{Introduction}
Recent work uses superpixels instead of square patches as the tokens of vision transformers~\cite{mei2024spformer,lew2025superpixel,aasan2025spitting}.
This use asks for more than a good segmentation: the algorithm must be fast on large images, run on GPUs, and, for end-to-end training, be differentiable.
Existing methods meet only some of these needs.
The most accurate non-learned methods in the benchmark of Stutz et al.~\cite{stutz2018superpixels}, such as ETPS~\cite{yao2015etps}, run at about 1\,MP/s on one thread. SLIC-style methods trade accuracy for speed, and differentiable SLIC~\cite{diffSLIC} is slow and memory-hungry on large images.

We propose \crisp{} (\textbf{C}luster-and-\textbf{R}ef\textbf{I}ne \textbf{S}uper\textbf{P}ixels).
It runs SLIC~\cite{achanta2012slic} on a block-averaged copy of the image, which gives a good global layout at a fraction of the cost.
It then refines the boundaries at increasing resolution with the connectivity-preserving pixel moves of ETPS.
Our contributions are:
\begin{itemize}
\item \crisp, a superpixel algorithm with ETPS-level accuracy that is 12--39$\times$ faster than ETPS on one CPU thread, scales to 256-megapixel images, and has a CUDA implementation.
\item \softcrisp, a differentiable counterpart with lower undersegmentation error than DiffSLIC~\cite{diffSLIC}. With CIELAB input, its CUDA implementation is also faster than an accelerated DiffSLIC, and it uses less memory even with hundreds of feature channels.
\item An evaluation on four datasets of the benchmark of Stutz et al.~\cite{stutz2018superpixels}, in which both differentiable methods are tuned with the same protocol.
\end{itemize}

\section{Related Work}
\paragraph{Classical methods.}
Superpixels group pixels into locally coherent regions, which reduces the number of elements to process while preserving object boundaries~\cite{takayama2016tracking,suzuki2018superpixel,yao2015etps,achanta2012slic,stutz2018superpixels}.
Efficient methods are based on geometric flows, watersheds or weighted clustering~\cite{levinshtein2009turbopixels,machairas2015waterpixels,li2015lsc}.
SNIC removes the iterations of SLIC and enforces connectivity from the outset~\cite{achanta2017snic}, and FastSCSP computes simply connected superpixels with CUDA~\cite{freifeld2015scsp}.

\paragraph{Learned and differentiable methods.}
Neural networks improve the segmentation by replacing hand-crafted color and position cues with learned features~\cite{suzuki2020superpixel,jampani2018ssn,yu2021edge,zhu2021learning}.
Other methods generate superpixels inside a model and optimize them together with the downstream task~\cite{suzuki2021implicit,suzuki2022clustering,yang2020superpixel,gadde2016superpixel}, which makes the speed and memory use of the segmentation part of the training cost.

\paragraph{Superpixel tokens.}
Vision transformers usually take square patches as tokens~\cite{dosovitskiy2020image}, and some methods adapt the patch size to the image content~\cite{ronen2023quadformer,havtorn2023msvit}.
Superpixels go further and provide tokens of irregular shape, either computed before the transformer~\cite{lew2025superpixel,aasan2025spitting,aasan2025dht,chen2025subobject} or learned inside the network~\cite{mei2024spformer,zhu2023superpixel,huang2022stvit}.

\begin{figure*}
      \centering
      \includegraphics[width=\textwidth]{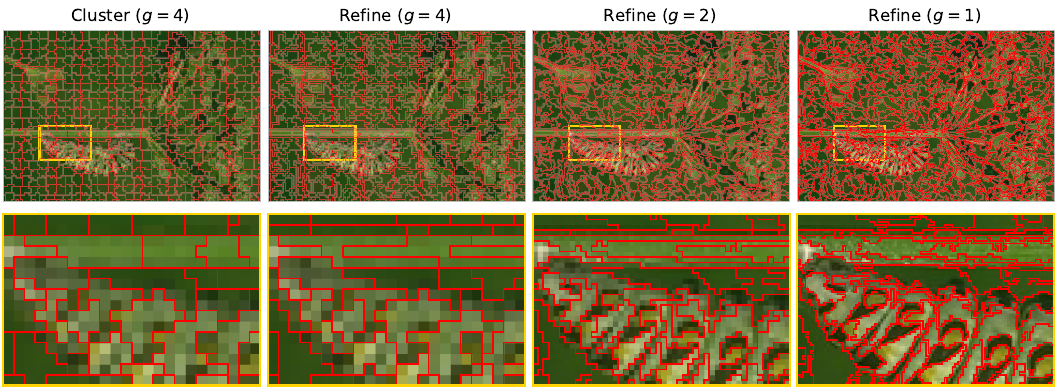}
      \caption{Coarse-to-fine refinement in \crisp{} ($f=4$, $S=16$). From left to right: the segments after clustering and after the refinement at levels $g=4$, 2 and 1, drawn on the image at that level. The bottom row enlarges the yellow box.}
      \label{fig:crisp-refine}
\end{figure*}

\section{Method}
\crisp{} and \softcrisp{} both work from a reduced image to the full resolution.
At level $g$, the $H\times W$ image is reduced by a factor of $g$, and $\Omega_g$ denotes its
$\lceil H/g\rceil\times\lceil W/g\rceil$ pixels; $\Omega_1$ is the full resolution.
A pixel $p=(p_y,p_x)\in\Omega_g$ has a feature $c_g(p)\in\mathbb{R}^{C}$, averaged over the block it covers, and a position
$\pi_g(p)=(gp_y+o_g,\,gp_x+o_g)$ in the original image, where $o_g=\lfloor g/2\rfloor$ for \crisp{} and $o_g=(g-1)/2$ for \softcrisp.
\crisp{} uses 8-bit CIELAB colors ($C=3$), whereas \softcrisp{} accepts arbitrary real-valued features.

For $K$ requested superpixels, we divide the image into a grid of square cells with side $S\approx\sqrt{HW/K}$ and initialize one segment per cell.
Let $\mathcal{K}_\mathrm{grid}$ be the set of these cells.
A segment $k$ is represented by its mean feature $\mu_k$ and mean position $x_k$.
Both methods use the SLIC distance
\begin{equation}
  d_k(p;\alpha)=\lVert c_g(p)-\mu_k\rVert_2^2+(\alpha/S)^2\lVert\pi_g(p)-x_k\rVert_2^2,
\end{equation}
where the compactness $\alpha\ge0$ controls the weight of the spatial term.
We write $m$ for the compactness of the clustering step and $m_\mathrm{ref}$ for that of the refinement step.

\subsection{CRISP}
\crisp{} first finds the layout of the segments on a reduced image, where clustering is cheap, and then only corrects their boundaries while returning to the full resolution.
It has three steps:
\begin{enumerate}
\item \textbf{Cluster.} We reduce the image by averaging the RGB values of each $f\times f$ block and convert the result to CIELAB.
      On this image (level $g=f$), we run $T$ iterations of SLIC: starting from the mean feature and position of each grid cell, every pixel is assigned to the closest center under $d_k(p;m)$ among those of the $3\times3$ grid cells around it, and the centers are recomputed.
      SLIC can leave a label in several disconnected pieces. We therefore make each 4-connected component a separate segment and merge those smaller than a quarter of a cell into the adjacent segment with a similar color.
\item \textbf{Refine.} We move pixels on the segment boundaries one at a time to a neighboring segment that fits them better.
      Let $\ell(p)$ be the current label of $p$, and let $\mathcal{N}_4(p)$ and $\mathcal{N}_8(p)$ be its 4- and 8-neighbors inside the image.
      The cost of assigning $p$ to segment $k$ is
      \begin{equation}
        \begin{aligned}
          E_k(p)={}&d_k(p;m_\mathrm{ref})\\
          &+w_b\sum_{r\in\mathcal{N}_8(p)}\mathbf{1}\{\ell(r)\ne k\},
        \end{aligned}
      \end{equation}
      where the second term, weighted by $w_b\ge0$, penalizes long boundaries.
      Each sweep visits the boundary pixels and moves $p$ to the lowest-cost segment among those of $\mathcal{N}_4(p)$ if this lowers the cost and does not disconnect the segment that $p$ leaves.
      The latter is checked from the 8-neighborhood alone with a lookup table, so every segment stays 4-connected.
      The segment means are updated after each sweep.
\item \textbf{Upsample.} Each label is copied to the $2\times2$ (or $3\times3$) pixels it covers at the next finer level.
      This leaves blocky boundaries, which step 2 corrects using the colors of that level.
      Steps 2 and 3 alternate until the full resolution $g=1$ has been refined.
\end{enumerate}

Figure~\ref{fig:crisp-refine} shows the segments after each stage.
Clustering already gives the rough layout, and the boundaries follow finer image structures as the refinement proceeds to higher resolutions.

\begin{table*}[t]
\centering\small
\caption{AMR / AUE / AUV (\%, lower is better) on the test sets of the benchmark. The top block lists SLIC and its variants, and the middle block the five best methods published with the benchmark on BSDS500 (by AMR + AUE). ``SLIC on block means'' is CRISP without the refinement. The best entry for each metric is in bold, excluding CRISP (more sweeps).}
\label{tab:quality}
\resizebox{\textwidth}{!}{%
\begin{tabular}{lcccc}
\toprule
 & BSDS500 & NYUV2 & SBD & SUNRGBD \\
\midrule
SLIC~\cite{achanta2012slic}   & 8.68 / 7.65 / 10.70 & 4.89 / 8.49 / 4.33 & 3.85 / 6.62 / 6.66 & 5.90 / 7.01 / 4.26 \\
fast-slic~\cite{fastslic}     & 8.04 / 7.29 / 9.35 & 5.33 / 8.07 / 3.73 & 3.46 / 6.29 / 5.18 & 6.68 / 6.63 / 3.26 \\
SNIC~\cite{achanta2017snic}   & 6.44 / 7.37 / 7.24 & 4.19 / 8.32 / 2.94 & 2.95 / 6.66 / 4.14 & 5.17 / 6.88 / 2.34 \\
\midrule
ERGC~\cite{buyssens2014ergc}   & 7.03 / 7.19 / 8.14 & 5.33 / 8.36 / 3.73 & 3.25 / 6.56 / 4.59 & 6.18 / 6.75 / 2.92 \\
CRS~\cite{conrad2013crs}       & 6.45 / 7.34 / 10.76 & 4.20 / 7.95 / 4.52 & 3.33 / 6.40 / 7.18 & 5.86 / 6.73 / 4.39 \\
ERS~\cite{liu2011ers}         & 6.23 / 7.65 / 13.00 & 3.48 / \textbf{7.72} / 6.25 & 2.07 / 6.32 / 8.27 & 4.39 / 6.64 / 6.14 \\
SEEDS~\cite{vandenbergh2015seeds} & \textbf{2.28} / 9.45 / 7.33 & \textbf{2.00} / 11.00 / 2.91 & \textbf{0.99} / 7.26 / 3.66 & \textbf{2.32} / 8.53 / 2.40 \\
ETPS~\cite{yao2015etps}       & 2.97 / 7.04 / \textbf{5.33} & 2.47 / 8.00 / \textbf{1.87} & 1.18 / 6.22 / 2.96 & 3.44 / \textbf{6.62} / \textbf{1.56} \\
\midrule
SLIC on block means           & 9.31 / 7.33 / 8.28 & 5.28 / 8.25 / 3.51 & 4.05 / 6.38 / 4.42 & 6.73 / 6.76 / 3.03 \\
CRISP                         & 2.87 / \textbf{6.98} / 5.43 & 2.18 / 8.08 / 2.03 & 1.20 / \textbf{6.17} / \textbf{2.94} & 2.95 / 6.71 / 1.66 \\
CRISP (more sweeps) & 2.66 / 6.99 / 5.25 & 2.02 / 8.10 / 1.90 & 1.15 / 6.17 / 2.89 & 2.76 / 6.72 / 1.56 \\
\bottomrule
\end{tabular}}
\end{table*}

\begin{table*}[t]
\centering\small
\caption{Ranks by AMR + AUE among the algorithms in Table~\ref{tab:quality}, without CRISP (more sweeps), and their mean over the four datasets.}
\label{tab:stutz-rank}
\begin{tabular}{lccccc}
\toprule
Method & BSDS500 & NYUV2 & SBD & SUNRGBD & Mean rank \\
\midrule
CRISP                         & 1 & 1 & 1 & 1 & \textbf{1.00} \\
ETPS~\cite{yao2015etps}       & 2 & 2 & 2 & 2 & 2.00 \\
SEEDS~\cite{vandenbergh2015seeds} & 3 & 6 & 3 & 3 & 3.75 \\
ERS~\cite{liu2011ers}         & 6 & 3 & 4 & 4 & 4.25 \\
CRS~\cite{conrad2013crs}      & 4 & 4 & 6 & 6 & 5.00 \\
SNIC~\cite{achanta2017snic}   & 5 & 5 & 5 & 5 & 5.00 \\
fast-slic~\cite{fastslic}     & 8 & 8 & 7 & 9 & 8.00 \\
SLIC~\cite{achanta2012slic}   & 9 & 7 & 10 & 7 & 8.25 \\
ERGC~\cite{buyssens2014ergc}  & 7 & 10 & 8 & 8 & 8.25 \\
SLIC on block means           & 10 & 9 & 9 & 10 & 9.50 \\
\bottomrule
\end{tabular}
\end{table*}

\paragraph{Settings.}
The reduction factor $f\le4$ is chosen such that it divides $S$ and leaves cells at least 4 pixels wide; if there is none, $f=1$ and step 3 is skipped.
We use $T=2$, and 6 sweeps on the reduced image, 2 on each intermediate level and 2 at full resolution (12, 8 and 8 for ``more sweeps'' in the experiments).
Segments of at most $1/16$ of the cell area do not lose further pixels, so that they do not vanish.

\paragraph{Difference to ETPS.}
\crisp{} takes its refinement step from ETPS, but not its coarse levels.
ETPS starts from a regular grid and moves whole blocks of pixels, whereas
\crisp{} clusters the reduced image with SLIC, which finds the global layout directly, and upsamples the labels.

\begin{figure*}[t]
\centering
\includegraphics[width=\textwidth]{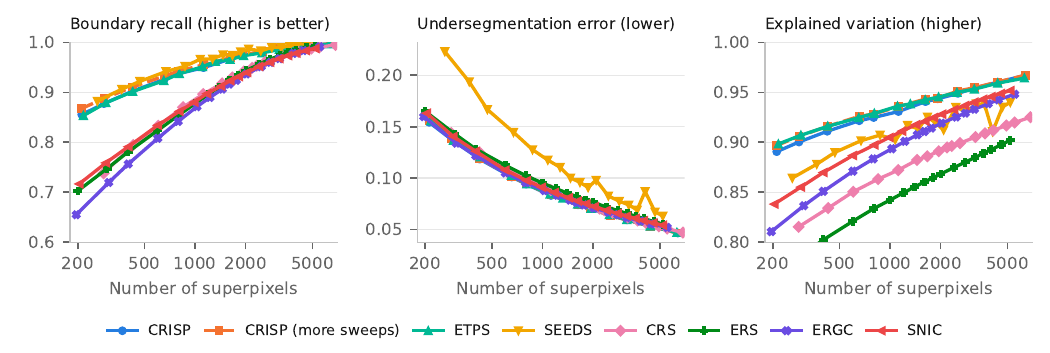}
\caption{Boundary recall, undersegmentation error and explained variation over the number of superpixels on the BSDS500 test set, for CRISP, the five best methods of the benchmark and SNIC. All methods are re-run and evaluated with the Python port of the benchmark's tools.}
\label{fig:curves}
\end{figure*}

\begin{figure*}[t]
\centering
\includegraphics[width=\textwidth]{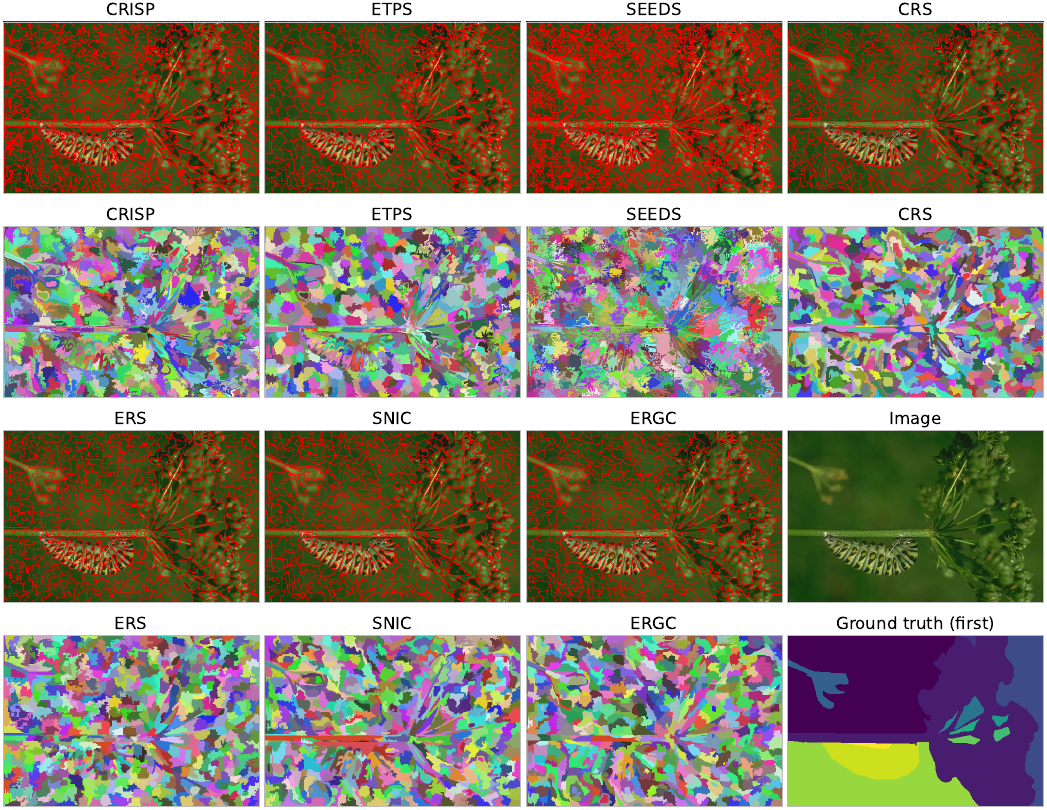}
\caption{Qualitative comparison of the non-differentiable algorithms on BSDS500 test image 35028, targeting about 600 superpixels. The first two rows show CRISP, ETPS, SEEDS and CRS at $S=16$, first with boundaries in red and then with random segment colors. The last two rows show ERS, SNIC and ERGC in the same format. The original image is in the third row and the first ground-truth annotation is in the fourth row at the right, with random segment colors.}
\label{fig:qualitative-nondiff}
\end{figure*}

\begin{figure}[t]
\centering
\includegraphics[width=\columnwidth]{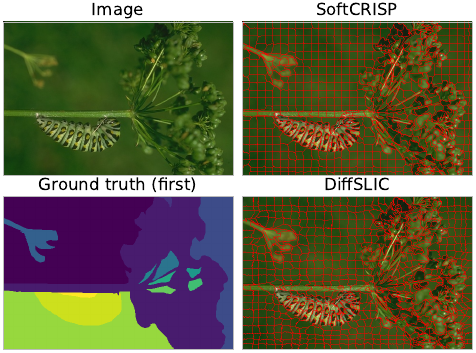}
\caption{Qualitative comparison of the differentiable algorithms on BSDS500 test image 35028, targeting about 600 superpixels.
The original image is at top left, SoftCRISP at top right, the first ground-truth annotation at bottom left, and DiffSLIC at bottom right, again with red boundaries.}
\label{fig:qualitative-diff}
\end{figure}
\subsection{SoftCRISP}
\softcrisp{} follows the same three steps but replaces the labels by soft assignments, so that gradients flow to the input features.
Each pixel $p$ is assigned to the grid cells $\mathcal{N}(p)\subseteq\mathcal{K}_\mathrm{grid}$ in the $3\times3$ neighborhood of its own cell, with probabilities $q_k(p)$ that sum to one over $k\in\mathcal{N}(p)$; for all other cells, $q_k(p)=0$.
\begin{enumerate}
\item \textbf{Cluster.} On the block-averaged features, soft k-means alternates between the assignment
      \begin{equation}
        q_k(p)\propto\exp(-d_k(p;m)/\tau)
      \end{equation}
      with temperature $\tau>0$ and the update of $\mu_k$ and $x_k$ as the $q_k$-weighted means of the features and positions.
\item \textbf{Refine.} At every level, including the coarsest one, the assignment also takes the 4-neighbors into account:
      \begin{equation}
        \begin{aligned}
          q_k(p)\propto{}&\exp(-d_k(p;m_\mathrm{ref})/\tau)\\
          &\times\Bigl(q_k(p)+\!\!\sum_{r\in\mathcal{N}_4(p)}\!\!q_k(r)+\epsilon\Bigr)^{\beta},
        \end{aligned}
      \end{equation}
      where the right-hand side uses the previous probabilities, $\beta\ge0$ is the weight of the neighborhood and $\epsilon=10^{-8}$.
      This favors segments that are already present around $p$, the soft counterpart of moving a pixel only to a neighboring segment.
      The means are updated as before.
\item \textbf{Upsample.} The probabilities are copied to the next finer level, and the means are recomputed.
\end{enumerate}
A hard label map is obtained by taking the most probable segment of each pixel and merging small fragments.
Unlike in \crisp, connectivity is encouraged but not guaranteed.

\section{Experiments}
\subsection{Setup}
\paragraph{Quality.}
We use the benchmark of Stutz et al.~\cite{stutz2018superpixels} and its evaluation tools on the test splits of BSDS500, NYUV2, SBD and SUNRGBD.
We report the average miss rate (AMR, 1 minus boundary recall), the average undersegmentation error (AUE) and the average
unexplained variation (AUV, 1 minus explained variation) in percent, averaged over 18 values of $K$ between 200 and 5200. Lower is better for all three.
\crisp{} uses the same parameters on all datasets ($m=10$, $m_\mathrm{ref}=0.5$, $w_b=0$).
Unless we re-ran a method, baseline numbers are those published with the benchmark; for SLIC-type baselines, the compactness is chosen per dataset on validation images.
SNIC~\cite{achanta2017snic} is not part of the benchmark~\cite{stutz2018superpixels}, so we run the authors' code, choose its compactness on the validation images (0.5, 0, 0 and 0.25 on the four datasets, respectively).

\paragraph{Differentiable methods.}
We compare \softcrisp{} with DiffSLIC on CIELAB input and apply the same fragment merging to both.
The hyperparameters of both are searched on 100 validation images with the same budget (60 random settings followed by 30 local perturbations).
The search minimizes the sum of miss rate and undersegmentation error at $K=400$, 1200 and 3600, with a penalty if the number of superpixels differs from $K$ by more than 15\%.
DiffSLIC is restricted to the features of its public implementation~\cite{diffSLIC}.
As a faster baseline, we also accelerated DiffSLIC at the PyTorch level.
Its output is the same up to $5\times10^{-5}$ in float32, so we use it for the quality evaluation as well.

\paragraph{Speed.}
Times include the color conversion and connectivity processing.
We report the best run after a warm-up, out of three on the GPU and at least two on the CPU (a single run for SNIC and scikit-image at 64\,MP).
The CPU is an Apple M2 Max (8 performance and 4 efficiency cores), and the GPU is an NVIDIA Tesla T4 (15\,GiB) on Google Colab.

\subsection{CRISP: quality}
Table~\ref{tab:quality} and Figure~\ref{fig:curves} show the results.
Compared with ETPS that is the best method among all methods reported in Stutz et al.~\cite{stutz2018superpixels}, CRISP with more sweeps is better in all three measures on BSDS500 and SBD.
On NYUV2 and SUNRGBD, it has a clearly lower AMR (2.02 vs.\ 2.47 and 2.76 vs.\ 3.44) and a similar AUV, but a 0.10 higher AUE.
SEEDS has the lowest AMR in the table on every dataset, but its AUE and AUV are worse than those of CRISP.
SNIC improves on SLIC in AMR and AUV, but its AMR is still 1.8--2.5 times that of CRISP.

The refinement is what provides the boundary accuracy: without it (SLIC on block means), the AMR is 2.3--3.4 times that of CRISP.
As with ETPS and SEEDS, the superpixels are irregular in shape (compactness 0.09 at 400 superpixels on BSDS500, 0.11 for ETPS).

Following Stutz et al.~\cite{stutz2018superpixels}, Table~\ref{tab:stutz-rank} ranks the algorithms of Table~\ref{tab:quality} by AMR + AUE on each dataset.
CRISP is first on all four datasets, followed by ETPS.

Figure~\ref{fig:qualitative-nondiff} compares the non-differentiable methods qualitatively on a BSDS500 test image.

\subsection{CRISP: speed}
\begin{table*}[t]
\centering\small
\caption{Speed in MP/s on one thread, on the same machine, with the benchmark's implementations plus SNIC, fast-slic and scikit-image. 481$\times$321 images (average of 50 BSDS500 test images)
at three numbers of superpixels $K$, and one 4\,MP image.}
\label{tab:speed-bench}
\begin{tabular}{lcccc}
\toprule
 & $K{=}400$ & $K{=}1200$ & $K{=}3600$ & 4\,MP, $K{=}3900$ \\
\midrule
ETPS~\cite{yao2015etps}       & 0.71 & 0.59 & 0.60 & 1.72 \\
SEEDS~\cite{vandenbergh2015seeds} & 0.67 & 0.67 & 2.69 & 3.33 \\
ERS~\cite{liu2011ers}         & 0.87 & 0.83 & 0.81 & 0.34 \\
CRS~\cite{conrad2013crs}      & 0.66 & 0.47 & 0.32 & 1.12 \\
ERGC~\cite{buyssens2014ergc}  & 3.05 & 2.94 & 2.82 & 2.02 \\
SLIC~\cite{achanta2012slic}   & 2.10 & 2.05 & 2.03 & 2.57 \\
preSLIC~\cite{neubert2014preslic} & 15.5 & 16.4 & 16.9 & 14.4 \\
fast-slic~\cite{fastslic}     & 43.9 & 39.7 & 34.4 & 44.0 \\
SNIC~\cite{achanta2017snic}   & 4.28 & 4.18 & 4.04 & 3.30 \\
scikit-image SLIC~\cite{walt2014skimage} & 1.63 & 1.49 & 1.37 & 1.82 \\
\midrule
CRISP                         & 26.6 & 23.1 & 7.4 & 42.9 \\
CRISP (more sweeps)           & 16.2 & 14.2 & 6.8 & 26.8 \\
\bottomrule
\end{tabular}
\end{table*}

\begin{table*}[t]
\centering\small
\caption{Speed in MP/s for increasing image size ($S=32$). The GPU row is measured on Google Colab, with the image already on the GPU; the other rows on the Apple M2 Max. ---: not measured.}
\label{tab:speed-scale}
\begin{tabular}{llcccc}
\toprule
 & & 1\,MP & 16\,MP & 64\,MP & 256\,MP \\
\midrule
CRISP & CPU, 1 thread   & 37  & 42   & 42   & 43  \\
CRISP & CPU, 8 threads  & 116 & 245  & 263  & 279 \\
CRISP & CUDA (T4)       & 228 & 357  & 303  & --- \\
\midrule
fast-slic~\cite{fastslic} & CPU, 1 thread & 47 & 42 & 41 & fails \\
SNIC~\cite{achanta2017snic} & CPU, 1 thread & 3.6 & 2.3 & 1.9 & fails \\
scikit-image SLIC~\cite{walt2014skimage} & CPU, 1 thread & 2.4 & 2.6 & 2.3 & --- \\
\bottomrule
\end{tabular}
\end{table*}
\begin{table*}[t]
\centering\small
\caption{AMR / AUE / AUV (\%, lower is better) of the differentiable methods with CIELAB input, tuned with the same protocol. CRISP is shown for reference. Both methods return up to 30\% more superpixels than requested; the metrics are integrated over the actual numbers.}
\label{tab:soft-quality}
\resizebox{\textwidth}{!}{%
\begin{tabular}{lcccc}
\toprule
 & BSDS500 & NYUV2 & SBD & SUNRGBD \\
\midrule
DiffSLIC~\cite{suzuki2021implicit} & 8.65 / 9.92 / 13.81 & 6.41 / 10.13 / 6.35 & 4.67 / 7.74 / 8.43 & 6.92 / 9.52 / 5.69 \\
SoftCRISP                         & 9.73 / 7.33 / 8.15 & 6.39 / 8.16 / 3.54 & 4.58 / 6.40 / 4.47 & 8.26 / 6.75 / 2.90 \\
\midrule
CRISP (reference)                 & 2.87 / 6.98 / 5.43 & 2.18 / 8.08 / 2.03 & 1.20 / 6.17 / 2.94 & 2.95 / 6.71 / 1.66 \\
\bottomrule
\end{tabular}}
\end{table*}

\begin{table}[t]
\centering\small
\caption{Time in ms, forward / forward+backward on a Tesla T4, $S=16$, with the tuned settings. SoftCRISP uses 3 input channels and DiffSLIC 15 (CIELAB and a 12-channel position embedding). The DiffSLIC input is the best setting of an earlier tuning; the final tuning selected 5 channels.}
\label{tab:soft-speed}
\scalebox{0.9}{
\begin{tabular}{lccc}
\toprule
 & DiffSLIC & DiffSLIC & SoftCRISP \\
 & original & accelerated & \\
\midrule
 0.24~MP & 125.3~/~317.6 & 9.41~/~33.4 & \textbf{2.49~/~5.87} \\
 1~MP    & 457.2~/~1263  & 32.0~/~80.2 & \textbf{5.25~/~16.2} \\
\bottomrule
\end{tabular}}
\end{table}

\begin{table}[t]
\centering\small
\caption{Time in ms (forward / forward+backward) and peak memory in the forward and backward pass (GiB) on a Tesla T4 at 0.24\,MP for $C$ input channels, $S=16$. SoftCRISP at $C=3$ is the same configuration as at 0.24\,MP in Table~\ref{tab:soft-speed}, but measured in a separate run; its times differ, which shows the variation between runs on Colab.}
\label{tab:channels}
\scalebox{0.92}{
\begin{tabular}{lcccc}
\toprule
$C$ & \multicolumn{2}{c}{DiffSLIC accelerated} & \multicolumn{2}{c}{SoftCRISP} \\
\midrule
3    & 9.20 / 28.8 & 0.15 & 3.52 / 8.41 & 0.097 \\
64   & 17.6 / 53.3 & 0.508 & 15.4 / 36.0 & 0.384 \\
256  & 33.2 / 182.9 & 1.91 & 76.9 / 154.5 & 1.16 \\
1024 & 122.4 / 685.6 & 7.48 & 374.3 / 707.8 & 4.25 \\
\bottomrule
\end{tabular}}
\end{table}

Table~\ref{tab:speed-bench} compares the speed on one thread.
CRISP is 37, 39 and 12 times faster than ETPS at $K=400$, 1200 and 3600, and 25 times faster on the 4\,MP image.
Compared with SNIC, it is 6.2, 5.5, 1.8 and 13 times faster.
fast-slic is faster than CRISP on the small images, but much less accurate (Table~\ref{tab:quality}); at 4\,MP their speeds are similar.
The speed drops at $K=3600$ on the small images because the cells are only 7 pixels wide and no coarse level is used.

Table~\ref{tab:speed-scale} shows the scaling with image size.
On the CPU, the speed does not decrease: CRISP runs at about 42\,MP/s on one thread from 16 to 256\,MP, and about six times as fast with eight threads.
fast-slic has a similar speed but is far less accurate (Table~\ref{tab:quality}) and fails above 65534 superpixels.
The public SNIC code fails at 256\,MP because of a 32-bit overflow.

The CUDA implementation peaks at 374\,MP/s on a 4\,MP image.
With host-device transfers, it reaches 207\,MP/s on a 64\,MP image, limited by the transfer.
Its accuracy on BSDS500 is about the same as that of the CPU version (AMR/AUE/AUV 2.85/6.97/5.32 vs.\ 2.87/6.98/5.43).

\subsection{SoftCRISP: quality}
SoftCRISP has a lower AUE and AUV than DiffSLIC on all four datasets (Table~\ref{tab:soft-quality}), for example an AUV of 8.15 vs.\ 13.81 on BSDS500.
Its AMR is similar on NYUV2 and SBD, but higher on BSDS500 (9.73 vs.\ 8.65) and SUNRGBD (8.26 vs.\ 6.92).
Both differentiable methods are far behind the hard CRISP in AMR.
Figure~\ref{fig:qualitative-diff} compares SoftCRISP and DiffSLIC qualitatively on the same image as in Figure~\ref{fig:qualitative-nondiff}.

\subsection{SoftCRISP: speed}
Table~\ref{tab:soft-speed} shows the times with CIELAB input.
Our accelerated DiffSLIC is 9.5--15.8 times faster than the original, and SoftCRISP is another 2.7--6.1 times faster, where the lower end uses the slower of our two runs at 0.24\,MP (Table~\ref{tab:channels}).
SoftCRISP also uses less memory: 0.33\,GiB at 1\,MP, compared with 0.73\,GiB for the accelerated and 4.34\,GiB for the original DiffSLIC.

With high-dimensional features, the speed advantage shrinks (Table~\ref{tab:channels}). 
At 256 channels, SoftCRISP is 2.3 times slower than accelerated DiffSLIC in the forward pass, but 1.2 times faster in forward and backward. At 1024 channels, it is 3.1 times slower in the forward pass and about equal in forward and backward.
Its memory use stays at 0.57--0.76 times that of accelerated DiffSLIC for every $C$.

\subsection{SoftCRISP: feature optimization}
\begin{figure*}[t]
\centering
\includegraphics[width=\textwidth]{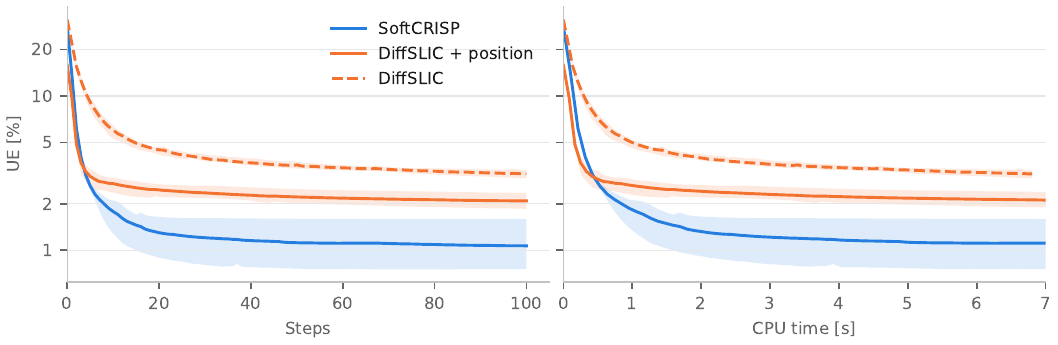}
\caption{Undersegmentation error (UE) of the hard labels while the input features are optimized on a single image, over steps (left) and CPU time (right, Apple M2 Max). Lines show the mean and bands the range over five random initializations.}
\label{fig:feature-optimization}
\end{figure*}

As a simple test of the gradients, we optimize the input features directly on BSDS500 test image 35028.
The features have 16 channels, are initialized with random noise, and are updated with Adam to minimize the UE to the first ground-truth annotation, computed with the soft assignments.
Both methods use the same $21\times31$ grid and normalize the features to unit length.
\softcrisp{} uses its settings for learned features, in which the neighborhood factor of the refinement is $\exp(\beta\bar q_k(p))$ with $\beta=4$, where $\bar q_k(p)$ is the mean of $q_k$ over $p$ and its 4-neighbors, treated as a constant in the backward pass.
Since \softcrisp{} has a spatial term, we also test DiffSLIC with a fixed position embedding.
The learning rate and temperature of each method are selected from the same 18 combinations on a separate initialization.

Figure~\ref{fig:feature-optimization} shows that \softcrisp{} converges to a lower UE: 1.1\% after 100 steps, compared with 2.1\% for DiffSLIC with the position embedding and 3.1\% without it.
It reaches a UE of 2\% after about 9 steps (1.0\,s) in all five runs, whereas DiffSLIC with the position embedding reaches it in only one run.
The temperature is important: with its default value ($\tau=0.02$ instead of the selected 0.6), \softcrisp{} stays at a UE of about 15\%, close to that of the regular grid.

\section{Limitations}
\crisp{} works on 8-bit CIELAB colors and not on arbitrary features, and its superpixels are as irregular as those of ETPS.
When the cells are smaller than 8 pixels, it has no coarse level and slows down to about 7\,MP/s per thread.
\softcrisp{} does not guarantee connectivity, is less accurate than \crisp, and loses its speed advantage with many channels.
We evaluate its quality with CIELAB input only, not separately for the CUDA kernels, and optimize features only on a single image; we test neither features learned by a network nor a downstream task such as superpixel tokens.
All GPU results are from a single Tesla T4, and speeds can differ substantially on other GPUs.

\section{Conclusion}
\crisp{} clusters a block-averaged image with SLIC and refines the boundaries from coarse to fine.
It matches the accuracy of ETPS at more than ten times the speed and scales to very large images on CPU and GPU.
Its differentiable version, \softcrisp, has a lower undersegmentation error than DiffSLIC and is faster and more memory-efficient on low-dimensional input.

\bibliographystyle{unsrtnat}
\bibliography{references}

\end{document}